\pdfoutput=1
\documentclass{article}
\usepackage[preprint]{colm2026_conference}

\usepackage{microtype}
\usepackage{hyperref}
\usepackage{url}
\usepackage{booktabs}
\usepackage{amsmath}
\usepackage{amssymb}
\usepackage{multirow}
\usepackage{xcolor}
\usepackage{graphicx}
\usepackage{tikz}
\usetikzlibrary{positioning, arrows.meta, shapes.geometric}
\usepackage[capitalise,noabbrev]{cleveref}

\definecolor{darkblue}{rgb}{0, 0, 0.5}
\hypersetup{colorlinks=true, citecolor=darkblue, linkcolor=darkblue, urlcolor=darkblue}

\title{Reverse-Verify-then-Forward: Building Optimal Synthetic Data for Training Small Language Models on Incremental Clinical Note Generation}

\author{Tathagata Raha, Clement Christophe, Praveenkumar Kanithi, Ronnie Rajan \\
M42 Health, Abu Dhabi, UAE \\
\texttt{traha@m42.ae}
}

\begin{document}

\maketitle

\begin{abstract}
Training a small language model for incremental clinical note generation requires intermediate document states: partial notes reflecting what should be documented after each segment of a conversation. These do not exist in any standard dataset. We treat their generation as a pipeline engineering problem. Using five frontier language models as both generators and evaluators, we work through each design decision: which model writes the best initial notes, whether intermediates should be built forward from scratch or peeled back from the complete note, which model verifies most reliably, and how to filter for quality. This required nearly 20{,}000 LLM-as-judge assessments across 2{,}000 clinical conversations and four note templates. We validate each decision by fine-tuning a 0.6B-parameter model on the resulting synthetic data. A judge reliability analysis adapted from the Cross-Examination Framework identifies the most calibrated evaluator for driving pipeline choices. Full-scale validation on 7{,}634 conversations confirms the design: a combined training mix of one-shot notes and backward-verified incremental deltas achieves 0.936 RoBERTa~F1 on stepwise fidelity and 0.883 on end-to-end note composition. The incremental data carries the primary signal. In a 9-model pairwise tournament, all three fine-tuned 0.6B-parameter variants beat their Kimi-K2.5 teacher on one-shot and self-chaining generation

\end{abstract}

\section{Introduction}
\label{sec:intro}

Physicians spend nearly twice as much time on documentation as on direct patient care~\citep{sinsky2016allocation}. Ambient scribing, automatically generating clinical notes from recorded conversations, has attracted considerable attention as a result, with GPT-4o-based systems showing high clinician satisfaction~\citep{ambientgpt2025} and Airbnb reporting a 3 to 9\% reduction in case handling time from fine-tuned incremental note models~\citep{airbnb2025notetaking}.

Small language models in the 0.6 to 1B parameter range are well-suited for clinical deployment: they run locally, keep patient data on-premise, respond fast, and cost far less than frontier models. Recent distillation work shows that carefully curated synthetic data can close much of the gap between small and large models. Condor~\citep{condor2025} found that 20K high-quality synthetic samples can outperform RLHF-trained models, and the IOA framework~\citep{ioa2025} reaches 94.7\% of teacher performance at under one-tenth the parameters.

The specific problem with \emph{incremental} note generation is the training data. Clinical notes have fixed structure, with named fields like Chief Complaint, History of Present Illness, Assessment, and Plan, updated selectively as new information arrives. Training an incremental model requires intermediate document states: what should the note look like after the first 30\%, or 60\%, of a conversation? Those states do not exist in any standard dataset. Only the full conversation and the final note are available.

\citet{maynez2025sumie} identified this gap for incremental entity summarization, finding that even state-of-the-art LLMs reach only 80.4\% F1 on attribute extraction and merging. The question is not whether LLMs can generate synthetic intermediates; any model can attempt it. The question is how to generate the best ones for training purposes.

We approach this as an engineering problem: a sequence of design decisions, each resolved empirically. We evaluate five frontier language models across targeted experiments and make the following contributions:

\begin{enumerate}
    \item A systematic comparison of five teacher LLMs as synthetic data generators, evaluated through nearly 20{,}000 LLM-as-judge assessments, with judge reliability analysis adapted from the Cross-Examination Framework~\citep{raha2026cef} to identify the most stable evaluator.
    \item Evidence that model strengths are task-dependent: the best note writer is not the best verifier. LLM-as-judge and reference-based metrics can point to different winners, with real implications for how synthetic data quality should be measured.
    \item A practical, domain-agnostic pipeline that pairs each model to its strength and transfers to any domain with structured documents and segmentable input.
\end{enumerate}

\section{Related work}
\label{sec:related}

Ambient scribing systems generate complete clinical notes in a single pass~\citep{specialtyscribe2025,medinotes2024,ambientgpt2025}; our focus is on generating the \emph{intermediate} states needed to train models that update notes incrementally.
Incremental summarization, updating summaries as new information arrives, is the closest task formulation.
\citet{hwang2024gujson} proposed JSON-based structured memory for incremental summarization, and Airbnb's production system~\citep{airbnb2025notetaking} uses human-in-the-loop correction with fine-tuned Mixtral.
Both are inference-time strategies; we address the complementary problem of generating training data.

REVTHINK~\citep{revthink2024} trains models on both forward reasoning and backward question generation, and \citet{wang2023selfconsistency} showed that consistency across reasoning paths improves chain-of-thought performance.
Our work applies backward verification to document generation.
Recent work on synthetic data quality~\citep{gunasekar2023textbooks,activesynthetic2024} emphasizes that not all generated data is equally useful.
LLM-as-judge evaluation~\citep{zheng2023judging} has become standard but carries known verbosity biases; we adapt judge reliability analysis from the Cross-Examination Framework~\citep{raha2026cef} to identify the most stable evaluator.
Our pipeline produces field-level diffs rather than complete notes, following the efficiency principle of structured editing~\citep{jsonwhisperer2025,struedit2024}.

\section{Experimental setup}
\label{sec:setup}

Our source data is NoteChat~\citep{notechat2023}, a dataset of 87{,}989 synthetic patient-doctor conversations: there are no predefined notes or templates. For clinical notes, we define, with the help of clinicians, four templates: SOAP (19 fields), ASPO (13 fields), Progress (9 fields), and Consultation (14 fields), specifying the named fields a clinician would fill in; full definitions are in \Cref{app:templates}. We sample 2{,}000 conversations (500 per template), stratified by length, and segment each into chunks of three turn pairs, averaging 4.67 chunks per sample.

Five frontier models serve as both generators and evaluators: GLM-4.7 (dense, ${\sim}$120B), Qwen3.5-122B (MoE, 10B active), Kimi-K2.5 (MoE, ${\sim}$32B active), Qwen3.5-397B (MoE FP8, 17B active), and GPT-OSS-120B (dense, 120B). All are served on 8$\times$ NVIDIA H100 GPUs with thinking mode disabled. For each model, the pipeline has two stages: generate a complete \emph{one-shot} note from the full conversation, then generate intermediate notes capturing what the note should contain after each chunk. We compare two strategies for the second stage in \Cref{sec:direction}.

The sections that follow each resolve one pipeline decision: which model generates the best notes (\Cref{sec:teacher-selection}), which direction produces the best intermediates (\Cref{sec:direction}), whether the best generator is also the best verifier (\Cref{sec:backward-model}), and how these choices translate into downstream model quality (\Cref{sec:dataset,sec:downstream}).

\section{Which teacher produces the best clinical notes?}
\label{sec:teacher-selection}

For each of the 2{,}000 samples, every model generates a one-shot note from the full conversation. All five models then act as judges: each receives the five notes for a sample (anonymized and shuffled) and ranks them from best to worst on completeness, clinical accuracy, and structure. Rankings are aggregated using \emph{Borda count}: rank 1 earns 5 points, rank 5 earns 1. This produces $5 \times 2{,}000 = 10{,}000$ judgments, of which 9{,}952 parsed successfully (99.5\%).



\begin{figure}[t]
\centering
\includegraphics[width=0.82\textwidth]{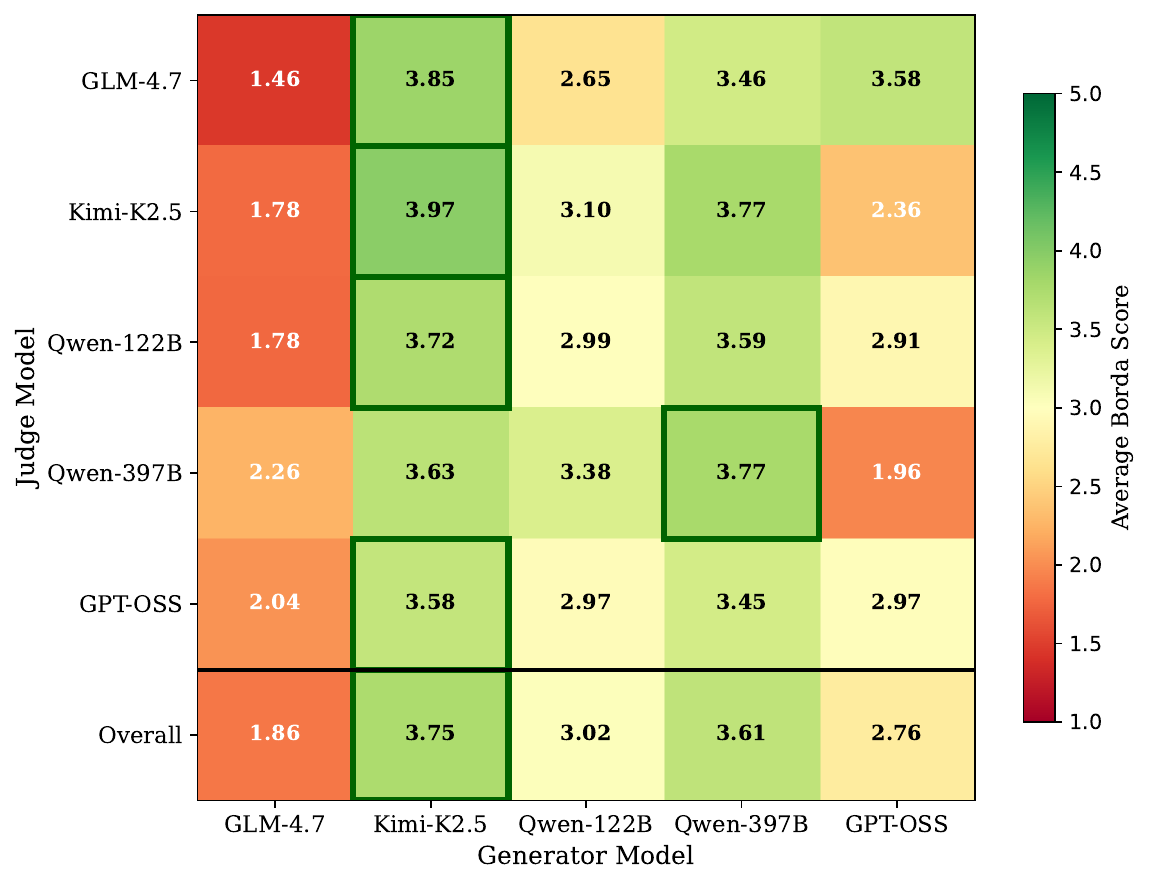}
\caption{Judge-generator Borda score heatmap (9{,}952 valid judgments). Each cell shows the average Borda score that the row judge assigned to the column generator's one-shot notes. Kimi-K2.5 receives the highest overall score (3.75). GLM-4.7 is ranked last by every judge, including itself. Qwen-397B's self-preference is visible (it assigns itself 3.77, its joint-highest score).}\label{fig:judge-heatmap}
\end{figure}

\Cref{fig:judge-heatmap} presents the complete judge-generator interaction as a heatmap, showing the average Borda score that each judge assigned to each generator's outputs.

\Cref{tab:oneshot-ranking} shows Kimi-K2.5 as the clear winner, ranked first by four of five judges with the highest average Borda score (3.75) and the highest rank-1 rate (37.1\% of samples where it was ranked best).
GLM-4.7 is ranked last by every judge, including itself.

\begin{table}[t]
\caption{One-shot teacher ranking by LLM judges (9{,}952 valid judgments from 5 judges). Borda count: rank 1 = 5 points, rank 5 = 1 point.}\label{tab:oneshot-ranking}
\centering
\begin{tabular}{lccc}
\toprule
Model & Borda (mean $\pm$ std) & Rank-1 Rate \\
\midrule
\textbf{Kimi-K2.5} & \textbf{3.75 $\pm$ 1.23} & \textbf{37.1\%} \\
Qwen3.5-397B & 3.61 $\pm$ 1.06 & 23.9\% \\
Qwen3.5-122B & 3.02 $\pm$ 1.11 & 12.4\% \\
GPT-OSS-120B & 2.76 $\pm$ 1.65 & 27.0\% \\
GLM-4.7 & 1.86 $\pm$ 1.02 & 3.4\% \\
\bottomrule
\end{tabular}
\end{table}





Inter-judge agreement, measured by Kendall's $\tau$ across aggregate generator rankings, averages 0.64 across all ten judge pairs. Kimi-K2.5 and Qwen-122B agree perfectly ($\tau = 1.0$), while GLM-4.7 and Qwen-397B diverge most ($\tau = 0.20$). Only Qwen-397B shows self-preference bias, ranking itself first while all other judges place it second. GLM-4.7 goes the other way: the only model to rank itself last. GPT-OSS-120B is the most inconsistent: second-highest rank-1 rate (27.0\%) but fourth-highest mean Borda (2.76), with a standard deviation of 1.65, nearly 1.5$\times$ any other model. Some of its notes are outstanding; others are not.

With five different judges producing different rankings, a natural question is: which judge should we trust?
For each sample, each generator's output receives five Borda scores (one from each judge).
We compute the median score across the five judges for each output, then measure how far each judge's score deviates from this median.
Averaging over all 2{,}000 samples and all five generator outputs per sample, we obtain a judge's \emph{mean distance from median}, a direct measure of how much a judge disagrees with the group (\Cref{tab:judge-calib}).

\begin{table}[t]
\caption{Judge calibration analysis (1{,}952 samples). Mean distance from median Borda score: lower means the judge is more aligned with the group. Per-generator breakdown reveals GLM is extremely harsh on GPT-OSS (1.012 distance, nearly a full Borda point from median).}\label{tab:judge-calib}
\centering
\begin{tabular}{lccccccc}
\toprule
& \multicolumn{5}{c}{Per-Generator Distance $\downarrow$} & & \\
\cmidrule(lr){2-6}
Judge & GLM & Kimi & Q122 & Q397 & GPT & Overall $\downarrow$ & Gen.\ Rank \\
\midrule
\textbf{Qwen-122B} & .311 & .441 & .445 & .401 & \textbf{.570} & \textbf{0.434} & 3rd \\
Kimi-K2.5 & \textbf{.302} & .503 & .484 & .528 & .648 & 0.493 & 1st \\
GLM-4.7 & .405 & .528 & .525 & \textbf{.473} & 1.012 & 0.588 & 5th \\
GPT-OSS & .515 & .636 & .608 & .571 & .697 & 0.605 & 4th \\
Qwen-397B & .597 & .606 & .637 & .517 & .975 & 0.666 & 2nd \\
\bottomrule
\end{tabular}
\end{table}


\textbf{Qwen-122B} is the most calibrated judge (overall distance 0.434), staying closest to group consensus across nearly every generator. Qwen-397B is the least calibrated (0.666) despite being the second-best generator: a strong model is not necessarily a strong evaluator. GLM-4.7 scores GPT-OSS a full Borda point from the median (1.012), the largest deviation in the matrix, suggesting systematic harshness toward that model's output style.

Kimi-K2.5 is the best one-shot teacher by strong multi-judge consensus (4/5 judges, Borda 3.75), and Qwen-122B is the most calibrated evaluator (overall distance from median: 0.434).
For our pipeline, we use Kimi-K2.5 as the one-shot teacher and Qwen-122B as the judge for all subsequent experiments.

\section{Forward or backward: which direction for intermediate states?}
\label{sec:direction}

With the best one-shot teacher identified, we now generate intermediate document states: snapshots of what the note should contain after each conversation chunk. Two strategies are possible.


\paragraph{Forward generation.}
Starting from an empty note, the teacher processes one chunk at a time, generating the full updated note after each chunk. The result is a sequence $D_1, D_2, \ldots, D_N$, where each note is conditioned on the previous one and the new chunk. Errors at step~$t$ propagate to all subsequent steps.

\paragraph{Backward verification.}
Starting from the complete one-shot note, we work in reverse. We remove the last conversation chunk and ask the model: for each field, is the content still supported by the remaining conversation? Each field is classified as \emph{verified} (keep), \emph{update} (revise), or \emph{N/A} (remove). We then remove the next-to-last chunk and repeat, producing a sequence of progressively simpler notes, each grounded in only the available evidence. Reversed chronologically, this sequence becomes incremental training data without the cascading errors of forward generation.


\paragraph{Comparison 1: LLM-as-judge preference.}
For 1{,}000 randomly sampled intermediate steps per model (across all templates and step indices), a judge receives the forward and backward notes at the same step along with the partial conversation available at that point, and selects which note better represents the document state.
We use the best judge identified in \Cref{sec:teacher-selection} via calibration analysis.
This produces 5{,}000 pairwise judgments across all five models (all parsed successfully).

Forward notes are preferred in \textbf{87.9\%} of comparisons (\Cref{tab:fwd-bwd}).
At first glance, this seems like a strong argument for forward generation.
But the preference varies systematically across models and steps.

\begin{table}[t]
\caption{Forward vs.\ backward preference by LLM judge (5{,}000 judgments). Forward notes are overwhelmingly preferred, but the margin varies by model.}\label{tab:fwd-bwd}
\centering
\begin{tabular}{lccc}
\toprule
Model & Fwd Win & Bwd Win & Tie \\
\midrule
GLM-4.7 & 80.2\% & \textbf{19.6\%} & 0.2\% \\
Qwen-122B & 84.4\% & 15.6\% & -- \\
Kimi-K2.5 & 89.3\% & 10.6\% & 0.1\% \\
Qwen-397B & 89.8\% & 10.2\% & -- \\
GPT-OSS & \textbf{95.8\%} & 4.2\% & -- \\
\midrule
\textbf{Overall} & \textbf{87.9\%} & 12.0\% & 0.1\% \\
\bottomrule
\end{tabular}
\end{table}

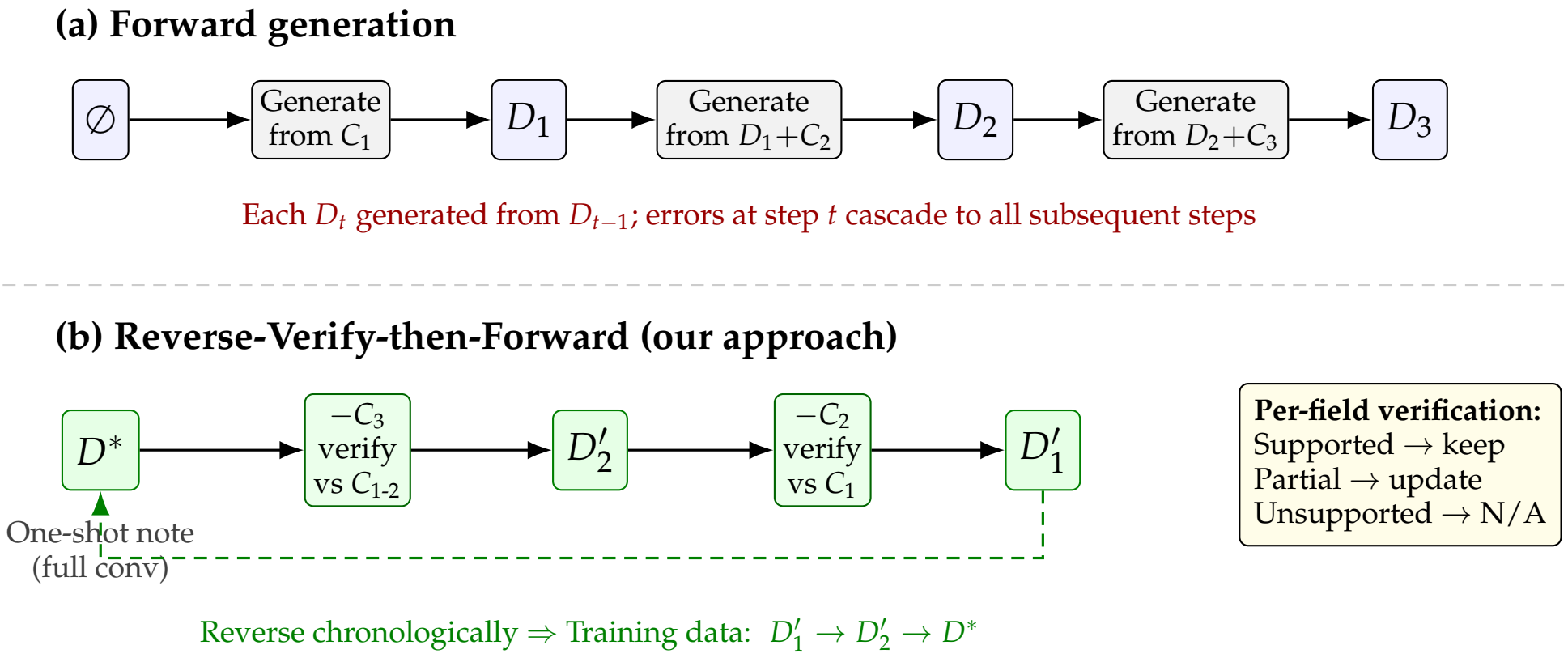
\begin{figure}[t]
\centering
\begin{tikzpicture}[
    note/.style={draw, rectangle, rounded corners=2pt, fill=blue!6,
        minimum height=0.65cm, font=\small, align=center, inner sep=3pt},
    gold/.style={draw, rectangle, rounded corners=2pt, fill=green!10,
        minimum height=0.65cm, font=\small, align=center, inner sep=3pt,
        draw=green!50!black},
    proc/.style={draw, rectangle, fill=gray!10, font=\scriptsize,
        align=center, minimum height=0.5cm, rounded corners=2pt, inner sep=2pt},
    ver/.style={draw, rectangle, fill=green!8, font=\scriptsize,
        align=center, minimum height=0.5cm, rounded corners=2pt, inner sep=2pt,
        draw=green!40!black},
    arr/.style={-{Latex[length=2mm]}, semithick},
    dasharr/.style={-{Latex[length=2mm]}, semithick, densely dashed, green!50!black},
]

\node[font=\bfseries\small, anchor=west] at (-5, 0.4) {(a) Forward generation};

\node[note] (empty) at (-4.5, -0.35) {$\emptyset$};
\node[proc] (g1) at (-2.7, -0.35) {Generate\\from $C_1$};
\node[note] (d1) at (-1, -0.35) {$D_1$};
\node[proc] (g2) at (0.8, -0.35) {Generate\\from $D_1{+}C_2$};
\node[note] (d2) at (2.65, -0.35) {$D_2$};
\node[proc] (g3) at (4.45, -0.35) {Generate\\from $D_2{+}C_3$};
\node[note] (d3) at (6.2, -0.35) {$D_3$};

\draw[arr] (empty) -- (g1);
\draw[arr] (g1) -- (d1);
\draw[arr] (d1) -- (g2);
\draw[arr] (g2) -- (d2);
\draw[arr] (d2) -- (g3);
\draw[arr] (g3) -- (d3);

\node[font=\scriptsize, red!60!black, align=center] at (0.8, -1.15)
    {Each $D_t$ generated from $D_{t{-}1}$; errors at step $t$ cascade to all subsequent steps};

\draw[gray!40, densely dashed] (-5.3, -1.7) -- (7.5, -1.7);

\node[font=\bfseries\small, anchor=west] at (-5, -2.15) {(b) Reverse-Verify-then-Forward (our approach)};

\node[gold] (os) at (-4.5, -3.05) {$D^*$};
\node[font=\scriptsize, gray!50!black, anchor=north, align=center] at (-4.5, -3.5)
    {One-shot note\\(full conv)};

\node[ver] (v1) at (-2.4, -3.05) {$-C_3$\\verify\\vs $C_{1\text{-}2}$};
\node[gold] (bd2) at (-0.5, -3.05) {$D'_2$};
\node[ver] (v2) at (1.4, -3.05) {$-C_2$\\verify\\vs $C_1$};
\node[gold] (bd1) at (3.2, -3.05) {$D'_1$};

\draw[arr] (os) -- (v1);
\draw[arr] (v1) -- (bd2);
\draw[arr] (bd2) -- (v2);
\draw[arr] (v2) -- (bd1);

\node[draw, rectangle, rounded corners=2pt, fill=yellow!10,
    font=\scriptsize, align=left, anchor=north west] at (4.8, -2.5)
    {\textbf{Per-field verification:}\\
     Supported $\to$ keep\\
     Partial $\to$ update\\
     Unsupported $\to$ N/A};

\draw[dasharr] (bd1.south) -- ++(0, -0.55) -| (os.south);
\node[font=\scriptsize, green!50!black, anchor=north] at (-0.5, -4.3)
    {Reverse chronologically $\Rightarrow$ Training data: \;$D'_1 \to D'_2 \to D^*$};

\end{tikzpicture}
\caption{Two strategies for generating synthetic intermediate document states.
\textbf{(a)}~Forward generation builds notes incrementally from an empty template; each step depends on the previous output, so errors at step~$t$ propagate to all subsequent steps.
\textbf{(b)}~Our approach starts from a high-quality one-shot note~$D^*$ and works backward: at each step, it removes the last conversation chunk and verifies every field against the remaining evidence (keep if fully supported, update if partially supported, mark N/A if unsupported). The verified backward sequence is then reversed chronologically to produce grounded training data.}\label{fig:generation-directions}
\end{figure}

\paragraph{Comparison 2: information preservation.}
Judge preference captures which note an LLM finds more informative. But for training data, the right question is which intermediate state more faithfully reflects what the note \emph{should} contain at that point. We measure this by computing field-level BERTScore between each intermediate note and the one-shot note from the same model:
\begin{align}
\text{Fwd-vs-OS}(t) &= \frac{1}{K}\sum_{j=1}^{K} \text{BERTScore}\bigl(D_t^{\text{fwd}}.F_j, \; D_N^{\text{os}}.F_j\bigr) \label{eq:fwd-os} \\
\text{Bwd-vs-OS}(t) &= \frac{1}{K}\sum_{j=1}^{K} \text{BERTScore}\bigl(D_t^{\text{bwd}}.F_j, \; D_N^{\text{os}}.F_j\bigr) \label{eq:bwd-os}
\end{align}
where $F_j$ denotes the $j$-th field, $K$ is the number of fields, and N/A fields contribute a score of~0. Crucially, each model is compared against its own one-shot note, not another model's output, so the metric captures how well each strategy recovers the \emph{same} teacher's standard.

The boundary conditions make the comparison asymmetric by construction. At step~0, no conversation has been processed: all fields are N/A in both directions, so both scores start at 0. At step~$N$, the backward note \emph{is} the one-shot note by definition, since no information has been removed, giving $\text{Bwd-vs-OS}(N) = 1.0$. The forward note at step~$N$, by contrast, is the result of $N$ sequential generation steps and diverges from the one-shot due to accumulated errors, so $\text{Fwd-vs-OS}(N) < 1.0$. The forward trajectory is therefore bounded away from the one-shot standard even at its final step, while the backward trajectory is guaranteed to reach it. What the comparison actually tests is what happens in between: does forward generation close the gap fast enough to be competitive at intermediate steps?

\begin{figure}[t]
\centering
\includegraphics[width=0.82\textwidth]{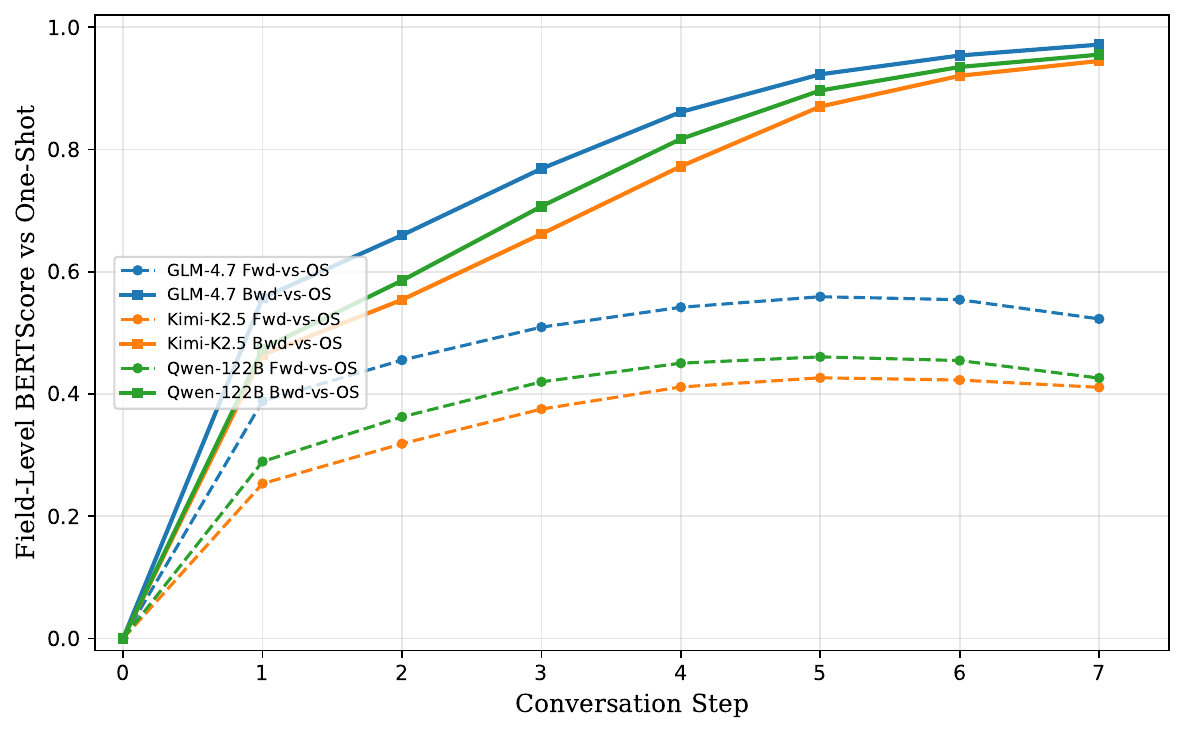}
\caption{Information preservation over steps: BERTScore of forward (dashed) and backward (solid) notes against the one-shot note from the same model. Both trajectories start from zero at step~0 (all fields N/A). Backward notes preserve more one-shot information at every step and converge to 1.0 by construction. Forward notes plateau around 0.4--0.56, never reaching the one-shot standard.}\label{fig:step-vs-os}
\end{figure}



Backward notes preserve more one-shot information at \emph{every} step for \emph{every} model (\Cref{fig:step-vs-os}), yet the judge prefers forward notes 87.9\% of the time. These two results are not in conflict. Forward notes accumulate content across steps, including hallucinated structure that reads as informative to a judge rewarding completeness. Backward notes contain only what the evidence supports, which looks sparse by comparison. For training data, faithfulness is the right objective: we want the model to learn what a note \emph{should} contain at each point, not what an LLM finds compelling. \textbf{We use backward verification for all intermediate states.}

\section{Does the best model also produce reliable backward steps?}
\label{sec:backward-model}

\Cref{sec:teacher-selection} identified Kimi-K2.5 as the best one-shot teacher.
\Cref{sec:direction} showed that backward verification produces more faithful intermediate states.
A natural question follows: can we use Kimi-K2.5 for the entire pipeline: both writing the one-shot note and verifying the intermediate states?
If so, the pipeline simplifies to a single-model solution.
If not, we need to pair the best writer with the best verifier.

We take Kimi's one-shot notes, the highest-quality starting point, and ask all five models to perform backward verification from this same starting point.
This isolates the backward verification ability: all models work from the same one-shot note, so differences in output quality reflect verification skill rather than one-shot quality.

For 1{,}000 randomly sampled intermediate steps (across all templates, step indices, and samples), each model performs backward verification from Kimi's one-shot note.
The best judge (identified via calibration analysis in \Cref{sec:teacher-selection}) then receives all five backward outputs at each step along with the partial conversation, and ranks them from best to worst.
We also measure information preservation: for each model's backward note at step~$t$, we compute the field-level BERTScore against Kimi's one-shot note.

\begin{table}[t]
\caption{Backward verification quality when all models verify from Kimi's one-shot note, judged by Qwen-122B (999 valid judgments across 1{,}000 sampled steps, 5 models). Kimi is the best verifier of its own notes.}\label{tab:backward-from-kimi}
\centering
\begin{tabular}{lcccc}
\toprule
Model & Borda (mean $\pm$ std) & Rank-1 Rate & Info Preserved \\
\midrule
\textbf{Kimi-K2.5} & \textbf{3.784 $\pm$ 0.98} & \textbf{45.8\%} & 0.689 \\
GPT-OSS-120B & 2.917 $\pm$ 1.12 & 24.5\% & 0.711 \\
GLM-4.7 & 2.823 $\pm$ 1.00 & 13.3\% & 0.708 \\
Qwen3.5-397B & 2.795 $\pm$ 1.09 & 21.2\% & \textbf{0.720} \\
Qwen3.5-122B & 2.600 $\pm$ 1.00 & 11.4\% & 0.686 \\
\bottomrule
\end{tabular}
\end{table}

\Cref{tab:backward-from-kimi} shows a clear answer: \textbf{Kimi is the best verifier of its own notes}, ranked first with a Borda score of 3.784 and a rank-1 rate of 45.8\%.
This means we \emph{can} use a single-model pipeline, Kimi for both one-shot generation and backward verification, without sacrificing verification quality.

GPT-OSS-120B emerges as a surprise. Despite being the weakest one-shot generator (4th by Borda), it is the second-best backward verifier (2.917) with strong information preservation (0.711).
This reinforces the task-dependent model strength finding: models have distinct generation and verification profiles.

A metric divergence also persists: while the judge ranks Kimi's backward notes highest, Qwen-397B achieves the highest \emph{information preservation} (BERTScore 0.720 vs.\ Kimi's 0.689, \Cref{tab:backward-info-preserved}).
Qwen-397B retains more of Kimi's original content verbatim, but the judge finds Kimi's backward notes, which may paraphrase or restructure while preserving meaning, to be better overall.
Per-step information preservation data (\Cref{tab:backward-info-preserved} in \Cref{app:extra-tables}) confirms that Qwen-397B retains the most raw content (BERTScore 0.720) while Kimi produces the most contextually appropriate verifications.

\section{Building the final training dataset}
\label{sec:dataset}

The preceding experiments point to a single-model pipeline: Kimi-K2.5 generates the one-shot note for each of the 7{,}634 NoteChat conversations and then performs backward verification on progressively truncated conversation segments to extract intermediate states.
Because each intermediate state is grounded in the available evidence by construction, no secondary filtering is needed.
The resulting corpus contains 6{,}894 full-note examples and 34{,}280 backward-verified field-update deltas.

We fine-tune Qwen3-0.6B-Base on this data using TRL SFTTrainer with FSDP2 on 4 GPUs for one epoch (learning rate $4{\times}10^{-5}$, effective batch size 32). The model predicts \emph{field-level deltas}; only the fields that changed at each step rather than complete notes.
Three training mixes are compared: \emph{oneshot-only} (6{,}894 full-note examples), \emph{incremental-only} (34{,}280 backward-verified deltas), and \emph{combined} (41{,}174 examples).

\section{Downstream model evaluation}
\label{sec:downstream}

On reference-based metrics, the combined model achieves 0.936 RoBERTa~F1 on teacher-forced evaluation and 0.883 on incremental merge, with incremental-only within 0.004 of combined; confirming that backward-verified deltas carry the primary training signal.

To place these numbers in context, we run a 9-model pairwise LLM-as-judge tournament.
The nine participants span the full distillation chain: Qwen3-0.6B (base, no fine-tuning), the three fine-tuned student variants (SFT-Oneshot, SFT-Incremental, SFT-Combined), the Kimi-K2.5 teacher, and four frontier models (GPT-OSS-20B, GPT-OSS-120B, Qwen3-30B, Qwen3-235B).
Two independent judges: Kimi-K2.5 in instant mode and Qwen3.5-397B with thinking disabled evaluate all 36 model pairs on three tasks:
\textbf{(i)}~\emph{Oneshot}: generate a complete note from the full conversation in one pass;
\textbf{(ii)}~\emph{Teacher-forced}: generate the updated note at each step given the gold previous state, then evaluate the final composed note;
\textbf{(iii)}~\emph{Self-chaining}: build the note incrementally using the SLM's own prior outputs rather than gold history.
Each pair is evaluated in both model orderings to correct for position bias, yielding approximately 250 valid comparisons per pair per judge and roughly 30{,}000 judgments in total.
Elo ratings are computed separately for each judge-task combination; \Cref{tab:elo} reports all six scores per model.

\begin{table}[t]
\caption{Elo ratings for all 9 models across three tasks and two independent judges (OS = Oneshot, TF = Teacher-forced, SC = Self-chaining; K = Kimi-K2.5 judge, Q = Qwen3.5-397B judge; $K{=}32$, start 1000). All three SFT student variants (0.6B) occupy the top three ranks in both Oneshot and Self-chaining columns across both judges.}\label{tab:elo}
\centering
\small
\begin{tabular}{lrrrrrr}
\toprule
Model & OS-K & OS-Q & TF-K & TF-Q & SC-K & SC-Q \\
\midrule
SFT-Oneshot (0.6B) & \textbf{1788} & \textbf{1629} & \textbf{1505} & 1166 & 1509 & 1528 \\
SFT-Incremental (0.6B) & 1439 & 1112 & 1460 & 1210 & \textbf{1540} & 1352 \\
SFT-Combined (0.6B) & 1402 & 1108 & 957 & \textbf{1239} & 1236 & 1518 \\
GPT-OSS-20B & 910 & 1197 & 1240 & 1188 & 819 & 1203 \\
GPT-OSS-120B & 987 & 1169 & 885 & 1079 & 1026 & 1242 \\
Kimi-K2.5 & 899 & 1177 & 933 & 925 & 970 & 749 \\
Qwen3-30B & 719 & 570 & 741 & 758 & 969 & 702 \\
Qwen3-235B & 471 & 394 & 554 & 719 & 489 & 522 \\
Qwen3-0.6B (base) & 385 & 645 & 724 & 716 & 442 & 183 \\
\bottomrule
\end{tabular}
\end{table}

All three fine-tuned 0.6B models sit in the top three Elo positions for both Oneshot and Self-chaining across both judges, outranking every frontier model including the 235B-parameter Qwen3-235B and the Kimi-K2.5 teacher.
SFT-Oneshot leads overall (average Elo 1521), followed by SFT-Incremental (1352) and SFT-Combined (1243).
The Teacher-forced columns show a tighter spread: SFT-Oneshot and SFT-Incremental lead by the Kimi judge, while SFT-Combined leads by the Qwen judge, reflecting the task sensitivity to which training data the student was exposed to, as discussed below.

To quantify the student--teacher gap directly, \Cref{tab:winrates} reports head-to-head win rates for all three fine-tuned student variants against Kimi-K2.5, using the Qwen3.5-397B judge.

\begin{table}[t]
\caption{Head-to-head win rates: each fine-tuned 0.6B variant vs.\ Kimi-K2.5 teacher, Qwen3.5-397B judge. All three students beat Kimi on Oneshot and Self-chaining. On Teacher-forced, SFT-Incremental and SFT-Combined (trained on incremental deltas) beat Kimi, while SFT-Oneshot (trained on full notes only) is near parity.}\label{tab:winrates}
\centering
\begin{tabular}{llc}
\toprule
Task & Model & Win\% vs Kimi \\
\midrule
\multirow{3}{*}{Oneshot}
& SFT-Oneshot & \textbf{55.9\%} \\
& SFT-Incremental & 52.3\% \\
& SFT-Combined & 50.9\% \\
\midrule
\multirow{3}{*}{Teacher-forced}
& SFT-Oneshot & 49.6\% \\
& SFT-Incremental & \textbf{56.0\%} \\
& SFT-Combined & 56.9\% \\
\midrule
\multirow{3}{*}{Self-chaining}
& SFT-Oneshot & \textbf{56.9\%} \\
& SFT-Incremental & 54.4\% \\
& SFT-Combined & 54.3\% \\
\bottomrule
\end{tabular}
\end{table}

All three fine-tuned 0.6B models beat Kimi-K2.5 on Oneshot and Self-chaining tasks.
On Teacher-forced, SFT-Incremental (56.0\%) and SFT-Combined (56.9\%) also beat Kimi, because they were trained directly on backward-verified incremental deltas, making them well-matched to the task.
SFT-Oneshot, trained only on full notes, is near parity on Teacher-forced (49.6\%): it defaults to verbose outputs on the delta task, which LLM judges do not penalize relative to Kimi's equally verbose style; the same verbosity preference observed in \Cref{sec:direction}.
Reference-based metrics (0.936 RoBERTa~F1 on teacher-forced for the combined model) confirm the SFT models' actual superiority on structured field extraction.

\section{Discussion and conclusion}
\label{sec:discussion}

The central finding of this work is that the direction in which synthetic intermediate states are generated matters more than the model that generates them. Backward verification is similar to peeling information away from a high-quality complete note rather than building it up from scratch. It produces training data that is more faithful to the conversation evidence at every step, even though LLM judges prefer the richer-looking forward outputs 87.9\% of the time. This metric divergence (\Cref{fig:metric-divergence-app}) extends the known verbosity bias in LLM-as-judge evaluation~\citep{zheng2023judging} to structured clinical documents: a judge that rewards completeness will favor hallucinated forward content over conservative backward extractions. For pipeline design, this means reference-based metrics and LLM preferences can point to opposite conclusions, and the choice of evaluation method shapes which design decision appears correct.

A second pattern that emerged across experiments is that model strengths are task-dependent. Kimi-K2.5 writes the best one-shot notes (Borda 3.75, 4/5 judges) and is also the best verifier of its own notes (Borda 3.78), enabling a single-model pipeline. But the best generator is not the best judge: Qwen-122B, a weaker writer, is the most calibrated evaluator (mean distance from median 0.434). These role-specific strengths suggest that pipeline construction benefits from treating generation, verification, and evaluation as separate selection problems.

The downstream results validate this approach. A 0.6B-parameter model trained on backward-verified synthetic data beats every frontier model in a 9-model pairwise tournament on one-shot and self-chaining generation, including the Kimi-K2.5 teacher that produced the training data. On teacher-forced incremental updates, the two variants trained on backward deltas (SFT-Incremental and SFT-Combined) also beat Kimi. These results hold across two independent judges and approximately 30{,}000 pairwise comparisons, and they are corroborated by reference-based metrics (0.936 RoBERTa~F1 teacher-forced, 0.883 incremental merge).

Nothing in the pipeline is specific to clinical notes. The method requires a document template, segmentable input, and a verification prompt that can be met by usecases such as entity profiling, dialogue summarization, legal briefs, incident reports, and meeting minutes. Any domain where documents are updated incrementally but intermediate training states are unavailable is a candidate.

\section*{Reproducibility statement}
All experiments use publicly available base models served on 8$\times$ NVIDIA H100 GPUs.
Source data is NoteChat~\citep{notechat2023} (87{,}989 conversations).
Note templates, prompts, evaluation scripts, and trained model checkpoints will be released upon acceptance.

\section*{Ethics statement}
All data used in this work is synthetically generated (NoteChat).
No real patient data was used at any stage.
The clinical note templates were designed by the authors and do not contain protected health information.
Models are intended for research purposes; clinical deployment would require validation with real patient data under appropriate IRB oversight.

\bibliography{references}
\bibliographystyle{colm2026_conference}

\appendix

\section{Teacher model details}
\label{app:teachers}

\begin{table}[h]
\caption{Teacher models evaluated. All served on 8$\times$ NVIDIA H100 GPUs with thinking mode disabled. Generation time covers the full pipeline (one-shot + forward + backward) on 2{,}000 samples.}\label{tab:teachers}
\centering
\begin{tabular}{lcccr}
\toprule
Model & Architecture & Active Params & Engine & Time (min) \\
\midrule
GLM-4.7 & Dense & $\sim$120B & SGLang & 128 \\
Qwen3.5-122B & MoE & 10B & SGLang & 100 \\
Kimi-K2.5 & MoE & $\sim$32B & SGLang & 972 \\
Qwen3.5-397B & MoE (FP8) & 17B & SGLang & 137 \\
GPT-OSS-120B & Dense & 120B & vLLM & 100 \\
\bottomrule
\end{tabular}
\end{table}

\section{Clinical note templates}
\label{app:templates}

NoteChat provides only patient-doctor conversations.
We define the following four clinical note templates, each specifying the fields a clinician would document.

SOAP template (19 fields).
Chief Complaint, History of Present Illness, Past Medical History, Past Surgical History, Family History, Social History, Current Medications, Allergies, Review of Systems, Vital Signs, Physical Examination, Labs/Imaging Results, Assessment/Impression, Plan, Follow-up, Patient Education, Referrals, Procedures, Additional Notes.

ASPO template (13 fields).
Assessment, Subjective, Plan, Objective, Chief Complaint, History of Present Illness, Review of Systems, Physical Examination, Vital Signs, Labs/Imaging, Medications, Allergies, Follow-up.

Progress note template (9 fields).
Chief Complaint, Interval History, Current Medications, Vital Signs, Physical Examination, Labs/Imaging, Assessment, Plan, Follow-up.

Consult note template (14 fields).
Reason for Consultation, History of Present Illness, Past Medical History, Past Surgical History, Medications, Allergies, Social History, Family History, Review of Systems, Physical Examination, Labs/Imaging, Assessment, Recommendations, Follow-up.

\section{Additional tables and figures}
\label{app:extra-tables}

\begin{table}[h]
\caption{Per-step information preservation: field-level BERTScore of each model's backward note against Kimi's one-shot note (1{,}000 sampled steps).}\label{tab:backward-info-preserved}
\centering
\begin{tabular}{cccccc}
\toprule
Step & GLM & Q122 & Q397 & GPT-OSS & Kimi \\
\midrule
1 & .646 & .637 & .648 & .643 & .632 \\
2 & .710 & .691 & .725 & .712 & .688 \\
3 & .752 & .726 & .773 & .754 & .737 \\
4 & .765 & .728 & .799 & .769 & .749 \\
5 & .798 & .750 & .821 & .802 & .750 \\
\bottomrule
\end{tabular}
\end{table}

\begin{figure}[h]
\centering
\includegraphics[width=\textwidth]{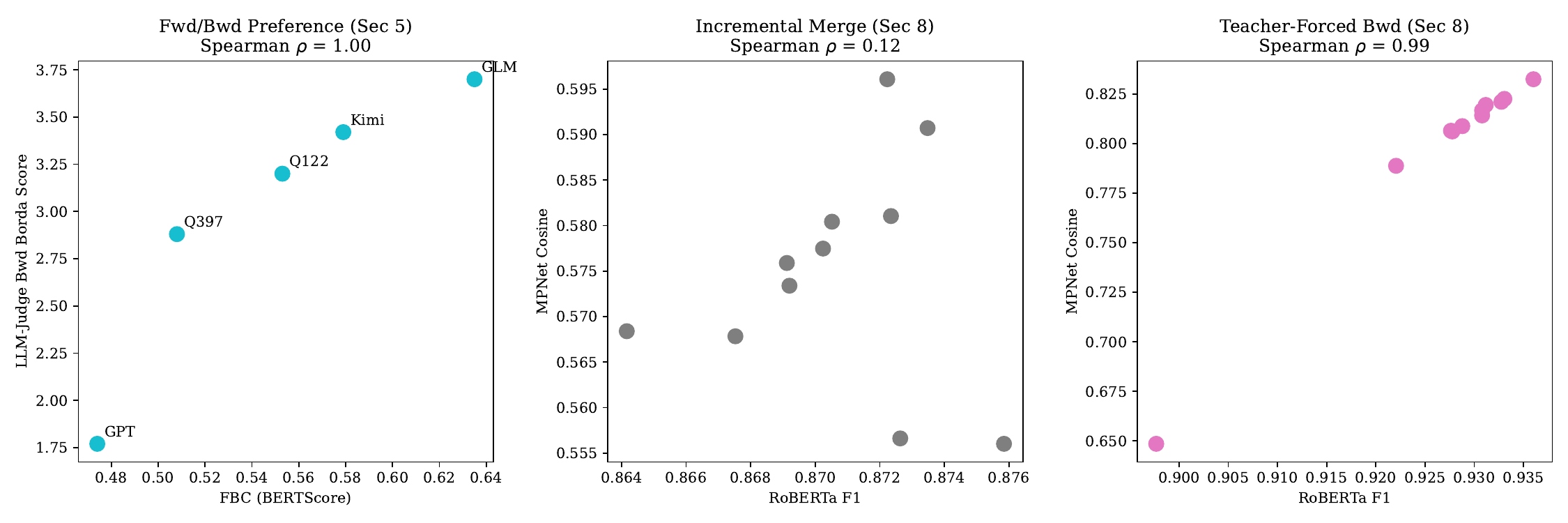}
\caption{Metric divergence across experiments. Left: backward verification ranking vs.\ FBC ($\rho = 1.00$). Center: incremental merge RoBERTa~F1 vs.\ MPNet ($\rho = 0.12$). Right: teacher-forced metrics ($\rho = 0.99$).}\label{fig:metric-divergence-app}
\end{figure}

\section{Pilot-scale data variation ablation}
\label{app:pilot-ablation}

Prior to the full-scale pipeline run, we conducted a pilot study on 2{,}000 conversations to evaluate whether different data curation strategies affect downstream SLM performance.
We fine-tuned Qwen3-0.6B-Base on 11 data variations and one baseline, each representing a distinct design choice in source model, generation direction, multi-model selection, or quality filtering.
All models were trained on the field-update delta format and evaluated under both protocols described in the main text: incremental merge and teacher-forced backward.
We report RoBERTa-large BERTScore~F1 (without baseline rescaling), MPNet cosine similarity, and BGE-M3 cosine similarity.

\paragraph{Data variations.}
\textbf{B2}: Baseline, full-note training only (no intermediate steps).
\textbf{V1}: Kimi backward intermediates (single best teacher).
\textbf{V2}: Per-sample consensus best-model backward intermediates.
\textbf{V3}: Kimi \emph{forward} intermediates.
\textbf{V4}: Kimi backward intermediates (identical to V1 in source, different sampling seed).
\textbf{V6}: Best-judge (Qwen-122B) selection of backward intermediates.
\textbf{V7}: Low judge-disagreement 50\% filter on Kimi backward (1{,}000 samples).
\textbf{V8}: High judge-margin 50\% filter on Kimi backward (1{,}000 samples).
\textbf{V9}: Composite top-50\% filter on Kimi backward (1{,}000 samples).
\textbf{V10}: Unanimous judge agreement filter on Kimi backward (288 samples).
\textbf{V11}: 80\% judge agreement filter on Kimi backward (796 samples).

\begin{table}[h]
\caption{Pilot-scale ablation: 11 data variations + baseline (B2), trained on 2{,}000-sample subsets and evaluated under dual protocols. RoBERTa~F1 (no baseline), MPNet cosine, and BGE-M3 cosine.}\label{tab:pilot-ablation}
\centering
\small
\begin{tabular}{l|ccc|ccc}
\toprule
& \multicolumn{3}{c|}{Incremental Merge} & \multicolumn{3}{c}{Teacher-Forced Backward} \\
Variant & Rob.\ F1 & MPNet & BGE & Rob.\ F1 & MPNet & BGE \\
\midrule
B2 & .876 & .556 & .676 & .898 & .649 & .739 \\
V1 & .873 & .591 & .697 & .933 & .821 & .859 \\
V2 & .869 & .573 & .684 & .929 & .809 & .849 \\
V3 & .873 & .557 & .668 & .922 & .789 & .835 \\
V4 & .872 & .581 & .690 & .933 & .823 & .860 \\
V6 & .868 & .568 & .679 & .928 & .806 & .847 \\
V7 & .870 & .577 & .684 & \textbf{.936} & \textbf{.832} & \textbf{.867} \\
V8 & .871 & .580 & .686 & .931 & .814 & .855 \\
V9 & .872 & \textbf{.596} & \textbf{.698} & .931 & .819 & .857 \\
V10 & .864 & .568 & .676 & .928 & .806 & .848 \\
V11 & .869 & .576 & .684 & .931 & .817 & .856 \\
\bottomrule
\end{tabular}
\end{table}

\paragraph{Observations.}
The incremental merge protocol shows a very tight spread (0.012 RoBERTa~F1 from best to worst), suggesting all backward-based variations produce viable end-to-end note composition.
The teacher-forced backward protocol is more discriminative (spread of 0.038 RoBERTa~F1).
B2 (full-note-only baseline) is the strongest on incremental merge but the weakest on teacher-forced backward, confirming that its training objective produces good merged notes but poor local deltas.
Quality filtering (V7--V11) does not consistently improve over unfiltered data (V1), and the most aggressive filter (V10, 288 samples) underperforms.
V7 (low-disagreement 50\% filter, 1{,}000 samples) achieves the highest teacher-forced scores, matching the full-scale V\_FINAL result.
Metric agreement varies by protocol: teacher-forced metrics correlate strongly across all three measures ($\rho \geq 0.99$), while incremental merge shows weak correlation between RoBERTa~F1 and MPNet ($\rho = 0.12$).

\end{document}